\documentclass[sigconf]{acmart}

\usepackage{booktabs}      
\usepackage{multirow}      
\usepackage{makecell}      
\usepackage{array}         
\usepackage{tabularx}      
\usepackage{threeparttable}
\usepackage{colortbl}      
\usepackage[table]{xcolor} 
\newcommand{\best}[1]{\textbf{#1}} %
\newcommand{\second}[1]{\underline{#1}}
\newcommand{\celltwo}[2]{\makecell[c]{#1\\#2}}
\usepackage{xcolor}

\AtBeginDocument{%
  }

\setcopyright{acmlicensed}
\copyrightyear{2026}
\acmYear{2026}
\setcopyright{cc}
\setcctype{by}
\acmConference[MMAsia '26]{ACM Multimedia Asia}{December 15--18, 2026}{Hanoi, AA, Vietnam}
\acmBooktitle{ACM Multimedia Asia (MMAsia '26), December 15--18, 2026, Hanoi, AA, Vietnam}
\acmDOI{10.1145/3862739.3863241}
\acmISBN{979-8-4007-3133-4/2026/12}

\begin{document}

\title{Continuous Diffusion-based Raw Noise Augmentation for Image Denoising}


\author{Hao Wang}
\affiliation{%
  \institution{National Tsing Hua University}
  \city{Hsinchu}
  \country{Taiwan}}
\email{howardwang23@gapp.nthu.edu.tw}

\author{Fu-Jen Tsai}
\affiliation{%
  \institution{National Tsing Hua University}
  \city{Hsinchu}
  \country{Taiwan}}
\email{fjtsai@gapp.nthu.edu.tw}

\author{Yi-An Chen}
\affiliation{%
 \institution{LITEON}
  \city{Taipei}
  \country{Taiwan}
  }
  \email{Alex.YA.Chen@liteon.com}

\author{Hsuan-Yu Shih}
\affiliation{%
 \institution{LITEON}
  \city{Taipei}
  \country{Taiwan}}
\email{Bob.Shih@liteon.com}

\author{Hong-Yu Chen}
\affiliation{%
 \institution{LITEON}
  \city{Taipei}
  \country{Taiwan}
  }
  \email{Eric.Chen@liteon.com}

\author{Ting-Yu Liu}
\affiliation{%
 \institution{LITEON}
  \city{Taipei}
  \country{Taiwan}
  }
  \email{Tim.Liu@liteon.com}

\author{Chia-Wen Lin}
\affiliation{%
  \institution{National Tsing Hua University}
  \city{Hsinchu}
  \country{Taiwan}}
\email{cwlin@ee.nthu.edu.tw}


\begin{abstract}
Image denoising aims to remove unwanted noise from captured images. Existing denoising models typically improve performance through sophisticated architectural designs. However, effective data augmentation methods for image denoising have been largely overlooked.
Because camera ISO varies continuously in real-world imaging pipelines, while existing denoising datasets and methods typically assume discrete noise levels, we propose a novel noise augmentation method that models ISO-dependent noise in continuous space.
We propose Continuous Diffusion-based Raw Noise Augmentation (CD-RNA) for raw image denoising, which generates dark frames conditioned on target ISO values to augment training data.
CD-RNA implicitly models noise in a continuous space, enabling it to generate noise patterns at ISO values unseen during training. To this end, we propose a novel Recursive Gain Amplifier Module that guides the noise synthesis process for unseen ISO values and improves the quality of continuous noise modeling.    
By sampling across various ISO values, CD-RNA can generate diverse noise patterns to augment training datasets. Experimental results demonstrate that CD-RNA produces realistic noise patterns, thereby boosting the performance of state-of-the-art denoising models. 
\end{abstract}



\begin{teaserfigure}
    \centering
    \includegraphics[width= 0.8 \textwidth]{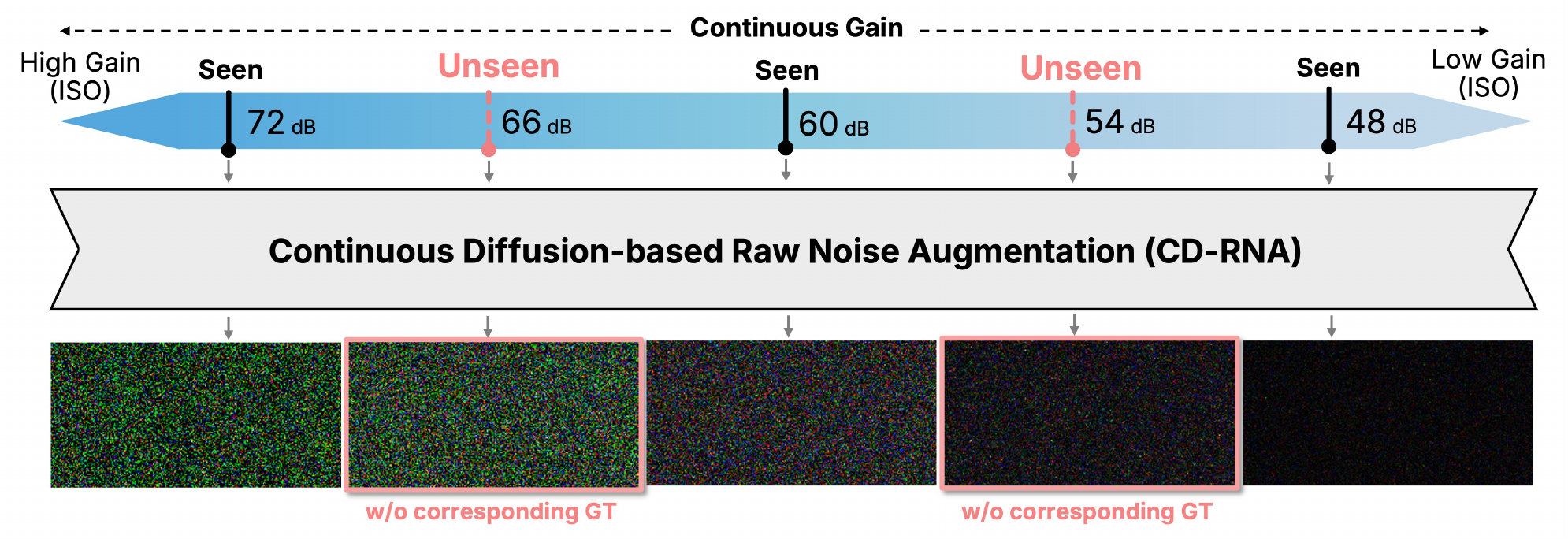}
    \caption{Overview of Continuous Diffusion-based Raw Noise Augmentation (CD-RNA). CD-RNA generates diverse dark frames conditioned on ISO values, including seen ISO ($48$, $60$, and $72$ dB) and unseen ISO ($54$ and $66$ dB) values. We then use the generated dark frames to augment the training data, improving denoising model performance.} 
    \label{fig:teaser}
\end{teaserfigure}

\maketitle

\section{Introduction}
\label{sec:intro}

RAW image denoising is a fundamental problem in computational photography and modern imaging systems. Because RAW images preserve sensor-level characteristics before image signal processing (ISP)~\cite{RL-AWB}, effective RAW image denoising is crucial to overall image quality. 
Although deep learning–based approaches~\cite{Restormer, SFHformer, Mambair} have demonstrated superior denoising performance, the costly paired noisy-clean data collection process~\cite{SID, SIDD, ELD, PMN, PolyU} inevitably hinders the development of this field.

%
Recently, several studies~\cite{ELD, LRD, RNSD} have explored noisy--clean data synthesis as a complementary strategy to improve denoising performance. 
However, existing approaches either rely on paired noisy--clean supervision to learn noise distributions~\cite{C2N, RNSD}, or require additional calibration process to estimate noise parameters~\cite{ELD, PG}. 
In practice, acquiring paired noisy--clean RAW images is cumbersome, as it requires a carefully controlled capture setup where the camera and scene must remain perfectly static during acquisition. 
%
Beyond collecting paired noisy--clean images, capturing dark frames~\cite{NMOH, SFRN} offers an alternative strategy for constructing noisy--clean training pairs. Since dark frames are acquired without light exposure, they contain only intrinsic sensor noise components, such as read noise and fixed-pattern noise.
%
However, existing dark-frame-based~\cite{NMOH, SFRN} approaches typically collect dark frames at a limited set of discrete ISO values and model each ISO independently. This design overlooks the continuous nature of ISO gain and restricts the ability to model smooth noise transitions across ISO values.

In practical imaging pipelines, ISO values form a continuous domain that modulates sensor noise characteristics. 
%
%
This continuous behavior reflects the underlying physical noise formation process in image sensors~\cite{NoiseMeasurement, CMOS_analysis}, where noise is gradually amplified by sensor gain.
Motivated by this observation, we model sensor noise in a continuous ISO space, implicitly capturing the ISO-dependent transition of noise characteristics. 

In this paper, we propose Continuous Diffusion-based Raw Noise Augmentation (CD-RNA), which generates realistic dark frames to improve denoising models during training. 
Motivated by the fact that ISO values form a continuous domain that modulates sensor noise characteristics, CD-RNA implicitly models noise representation in a continuous space.
As shown in Fig.~\ref{fig:teaser}, this enables CD-RNA to generate noise patterns with ISO values that are unseen during training, thereby improving the robustness and generalization ability of denoising models in real-world imaging scenarios. 
To model noise in a continuous space, we propose a Recursive Gain Amplifier Module (RGAM) that amplifies noise values following the physical formation of sensor noise. 
During training, RGAM decomposes a target ISO into two additive ISO terms and performs recursive amplification accordingly. This design encourages the model to learn smooth ISO-dependent transitions of noise across ISO values, thereby improving generalization to unseen ISO conditions.
Additionally, motivated by the strong generalization ability of diffusion models~\cite{DDPM, DDIM}, CD-RNA employs an ISO-conditioned diffusion model to generate realistic dark frames for corresponding ISO values. Our contributions are summarized as follows:
\begin{itemize}
\item We propose Continuous Diffusion-based Raw Noise Augmentation (CD-RNA), an effective noise augmentation method that implicitly models noise representation in a continuous space for raw image denoising. 

\item We propose a Recursive Gain Amplifier Module (RGAM) that models the physical gain amplification process, enabling generalization to unseen ISO values.

\item Experimental results demonstrate that CD-RNA generates realistic noisy images and significantly improves state-of-the-art denoising models on both seen and unseen ISO values.

\end{itemize}
\section{Related Work}

\subsection{Image Denoising Models}
Traditional image denoising methods employ signal processing techniques~\cite{DWT}, to suppress image noise.
With the advancement of deep learning, CNN-based~\cite{DnCNN, NAFNet, FFDNet, ConverseNet} and Transformer-based~\cite{MPRNet, Uformer, PromptIR, MoE-DiffIR, SUPIR, SFHformer} methods have demonstrated remarkable denoising performance.
%
Zhang et al.~\cite{DnCNN} introduce a deep CNN-based framework with residual learning to effectively address Gaussian image denoising.
%
%
Inspired by Vision Transformers~\cite{transformer, ViT}, Zamir et al.~\cite{Restormer} propose an efficient denoising architecture that employs channel-wise attention to reduce memory complexity while enhancing feature interactions.
Jiang et al.~\cite{SFHformer} propose a hybrid CNN–Transformer architecture with strip-based attention, which efficiently captures long-range spatial dependencies while preserving structural details.
Despite the progress in architectural design, denoising performance still heavily depends on large-scale and diverse training data.
Therefore, recent works have explored noise augmentation and synthesis techniques to improve denoising performance.

\subsection{Noise Synthesis Models}
In addition to improving denoising performance through architectural design, several works~\cite{ELD, GANbased, C2N, NormalizingFlow, sRGBNoiseFlow, Calibration-free, PMN, Rawgment} have developed noise synthesis models to enhance denoising performance. These methods can generally be categorized into physics-based and learning-based approaches.

\noindent\textbf{Physics-based Methods.}
Physics-based approaches explicitly model sensor noise according to the imaging formation process, typically decomposing it into signal-dependent components (e.g., photon shot noise) and signal-independent components (e.g., read noise, dark current noise, and thermal noise). 
Wei et al.~\cite{ELD} adopt a Poisson--Gaussian model~\cite{PG, NoiseMeasurement} with device-specific calibration procedures, which often require additional flat-field captures for parameter estimation. 
%
%
Li et al.~\cite{NMOH} simplifies data acquisition by relying only on dark-frame collections for signal-independent noise modeling. 
While physically interpretable, these methods rely on ISO-specific calibration and handcrafted assumptions, limiting scalability for complex real-world noise and treating ISO values independently without modeling structured gain transitions.

\noindent\textbf{Learning-based Methods.}
Learning-based approaches directly learn noise distributions using deep neural networks. 
Lu et al.~\cite{NoiseDiff} and Wu et al.~\cite{RNSD} adopt diffusion models~\cite{DDPM, DDIM} to generate noisy-clean images.    
Some learning-based approaches further incorporate physical priors into the modeling process by explicitly separating signal-dependent and signal-independent noise components. 
%
%
While Zhang et al.~\cite{LRD} adopt a hybrid strategy that generates signal-dependent noise via Poisson sampling while learning signal-independent noise using a GAN-based generator, together with adversarial training for noise domain alignment.
Although learning-based approaches~\cite{NoiseDiff, RNSD, C2N, LRD} capable of modeling complex real-world noise, these methods heavily rely on well-aligned noisy-clean image pairs. 
Moreover, these methods typically treat ISO values as discrete conditioning variables during training, without explicitly modeling their inherent continuity in the gain domain.
In contrast, our approach models noise patterns in a continuous ISO space using only a limited number of dark frames, enabling the synthesis model to capture the correlated evolution of noise across ISO values.

\section{Proposed Method}
Given an ISO value, our goal is to generate the corresponding dark frame that represents sensor noise, including ISO values unseen during training.
In the beginning, we introduce the image and noise formation models. Next, we describe the architecture of the proposed Continuous Diffusion-based Raw Noise Augmentation (CD-RNA). Finally, we present the overall noise synthesis pipeline of CD-RNA.

\subsection{Image and Noise Formation Model}
RAW images contain unprocessed sensor measurements before the ISP pipeline~\cite{CMOS_analysis, ELD}, directly reflecting the physical image formation process and intrinsic sensor noise.
We formulate sensor noise as
\begin{equation}
I_N = K_d \big( K_a (Q(X + N_p) + N_1) + N_2\big)
\end{equation}
where $I_N \in \mathbb{R}^{H\times W \times 4}$ denotes the noisy image generated by the real sensor. 
$X \in \mathbb{R}^{H\times W \times 4}$ denotes the number of incident photons proportional to scene irradiance.
$N_p \in \mathbb{R}^{H\times W \times 4}$ represents signal-dependent shot noise arising from the stochastic arrival of photons. 
$Q \in \mathbb{R}^{1}$ denotes the quantum efficiency of the sensor, representing the photon-to-electron conversion efficiency.
$K_a \in \mathbb{R}^{1}$ denotes the analog gain, and $K_d \in \mathbb{R}^{1}$ denotes the digital gain. 
$N_1 \in \mathbb{R}^{H\times W \times 4}$ denotes pre-ADC signal-independent noise, and $N_2 \in \mathbb{R}^{H\times W \times 4}$ denotes post-ADC signal-independent noise.
Specifically, $N_1$ primarily consists of noise components that arise prior to the readout circuits, such as dark-current noise and thermal noise. 
In contrast, $N_2$ corresponds to noise introduced during the later stages of image formation, including banding artifacts caused by non-uniform readout circuits and quantization noise resulting from bit-depth conversion.
Following~\cite{NMOH}, we assume $K_d = 1$ without loss of generality as
\begin{equation}
\begin{aligned}
I_{N} 
&= \underbrace{K_a (Q(X + N_p))}_{\text{signal-dependent}}
 + \underbrace{K_a N_1 + N_2}_{\text{signal-independent}} \\
\end{aligned}
\label{eq:divide_result}
\end{equation}

When capturing dark frames $I_{dark} \in \mathbb{R}^{H\times W \times 4}$ with the lens fully covered ($X=0$), the signal-dependent component vanishes and the image formation model reduces to
\begin{equation}
I_{dark} = K_a N_1 + N_2
\label{eq:signal_inde}
\end{equation}
where $N_1$ is amplified by the analog gain $K_a$, while $N_2$ remains gain-independent. 
This multiplicative structure indicates that noise distributions across ISO values are inherently correlated through gain scaling, rather than forming independent discrete patterns.

Due to the multiplicative nature of analog amplification, the analog gain $K_a$ can be decomposed as $K_a = K_{a1} \times K_{a2}$, which indicates that the overall amplification can be interpreted as a sequence of progressive gain transformations, where the signal is first amplified by $K_{a1}$ and subsequently by $K_{a2}$ as
\begin{equation}
I_{dark} = K_{a2}\big(K_{a1} N_1\big) + N_2
\label{eq:signal_inde_decompose}
\end{equation}
Motivated by this observation, we design a gain amplifier network that progressively amplifies the input signal $N_1$ using sequential gains $K_{a1}$ and $K_{a2}$. 
This process enables the target ISO value $K_a$ to be decomposed into two intermediate ISO values $K_{a1}$ and $K_{a2}$, allowing noise features to be modeled in a continuous space during training.

However, the multiplicative formulation inherently restricts ISO sampling, since many ISO values cannot be decomposed into valid gain factors.
To address this issue, we perform gain decomposition in the decibels (dB) domain, where multiplicative gain becomes additive and allows more flexible ISO decomposition.
We reformulate the analog gain $K_a$ in the dB domain as $K_a^{dB} = 20\log_{10}(K_a)$, where $K_a^{dB}$ denotes the analog gain measured in decibels.
Finally, the analog gain $K_a^{dB}$ can be decomposed into two additive gain increments in the dB domain as
\begin{equation}
K_a^{dB} =  20\log_{10}(\prod_{i=1}^{2} K_{ai}) = \sum_{i=1}^{2}20\log_{10}(K_{ai}) = \sum_{i=1}^{2} K_{ai}^{dB}
\end{equation}
This process enables us to randomly decompose a target ISO value into two additive unseen ISO values. For example, an ISO value $K_a^{dB}=72$ can be decomposed into two additive gain components (e.g., $20 + 52$). Next, we detail the proposed CD-RNA framework.

\subsection{CD-RNA}
\begin{figure}[tb]
    \centering
    \includegraphics[width=\linewidth]{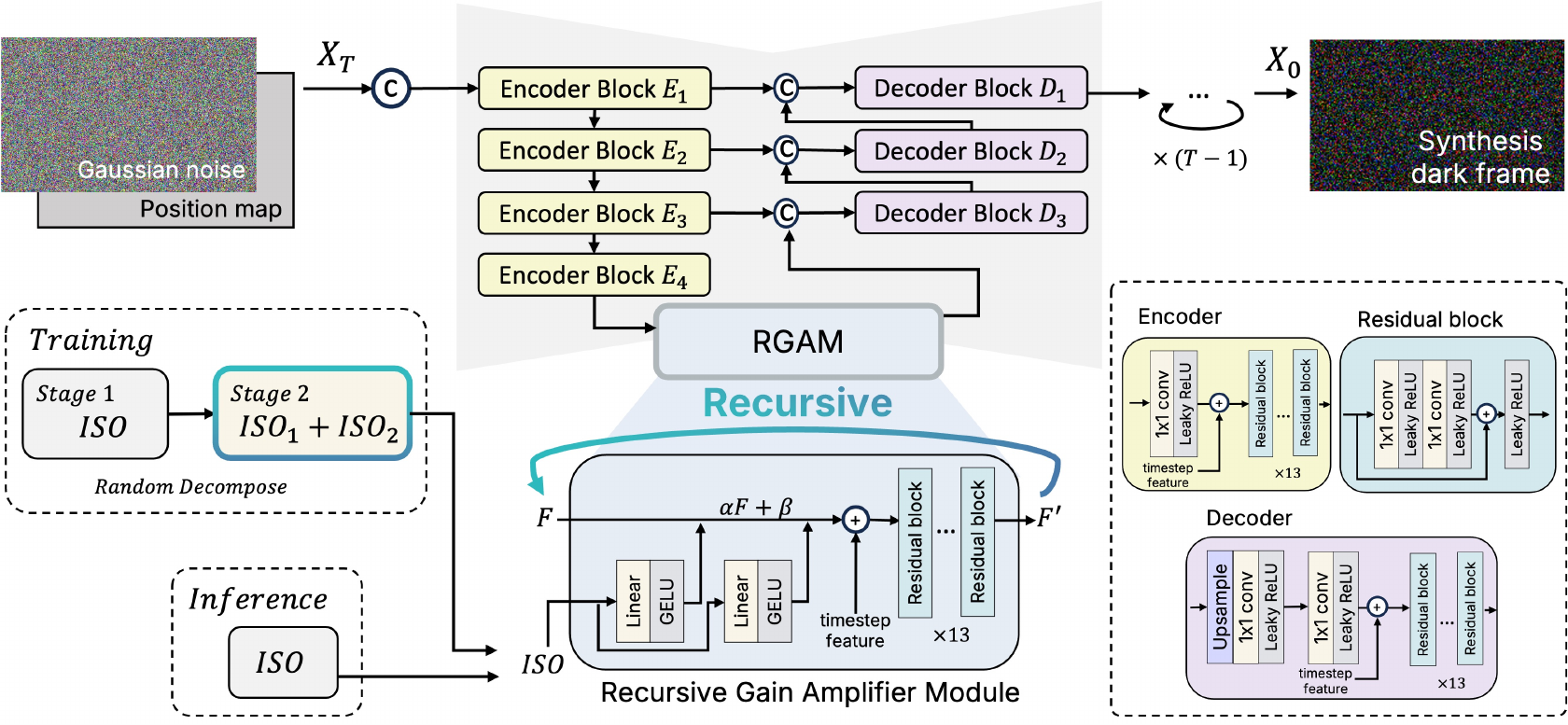}
    \caption{Overview of the proposed CD-RNA. CD-RNA is a conditional diffusion model that generates dark frames conditioned on the input ISO value.
    }
    \label{fig:framework} 
    \vspace{-1.2em}
\end{figure}
CD-RNA is a conditional diffusion model that takes an ISO value to generate the corresponding dark frame, as shown in Fig.~\ref{fig:framework}. Therefore, we can augment the training set by using various ISO values to improve a denoising model's performance.  
In particular,  we propose a Recursive Gain Amplifier Module (RGAM) that leverages the ISO decomposition property to guide the noise synthesis process for unseen ISO values, where unseen ISO values refer to ISO values without corresponding dark-frame ground truth.
Next, we present CD-RNA's training and inference procedures.

\noindent\textbf{Training Stage.}
CD-RNA aims to model the distribution of dark-frame under different ISO values. Following DDPM~\cite{DDPM}, in the forward diffusion process, Gaussian noise is gradually added to the dark-frame $x_0 \in \mathbb{R}^{H\times W \times 4}$ over $T$ steps with a set of hyperparameters $\{\alpha_t\in(0, 1)\}$ to generate a sequence of $\{x_1, ..., x_T\}$ as
\begin{equation}
q(x_t|x_{t-1}) = \mathcal{N}(x_t; \sqrt{\alpha_t}x_{t-1}, (1-\alpha_t)\mathbf{I})
\end{equation}
which can further be reparameterized as
\begin{equation}
x_t = \sqrt{\bar{\alpha}_t}x_0 + \sqrt{1-\bar{\alpha}_t}\,\epsilon
\end{equation}
where $\epsilon \sim \mathcal{N}(0, \mathbf{I})$ and $\overline{\alpha}_t=\prod_{i=1}^{t}\alpha_i$.
In the reverse process, the dark frame image $x_0$ is iteratively restored from the 
purely noisy image $x_T$ that conditioned on spatial coordinates $P\in \mathbb{R}^{H\times W \times 1}$, and the target ISO value $K_a^{dB}$ as 
\begin{equation}
p_\theta(x_{t-1}|x_t, P, K_a^{dB}) 
= \mathcal{N}(x_{t-1}; \mu_\theta(x_t, P, K_a^{dB}, t), \sigma_t^2 \mathbf{I})
\label{eq:reverse_process}
\end{equation}
where the mean is parameterized through the predicted noise $\epsilon_\theta(x_t, P, K_a^{dB}, t)$ as
\begin{equation}
\mu_\theta(x_t, P, K_a^{dB}, t)
=
\frac{1}{\sqrt{\alpha_t}}
\left(
x_t
-
\frac{1-\alpha_t}{\sqrt{1-\bar{\alpha}_t}}
\epsilon_\theta(x_t, P, K_a^{dB}, t)
\right)
\label{eq:mu_parameterization}
\end{equation}
Here, $\epsilon_\theta(x_t,P,K_a^{dB},t)$ is the proposed CD-RNA. 
Next, we detail the architecture of CD-RNA.
As shown in Fig.~\ref{fig:framework}, in the beginning, CD-RNA utilizes a four-stage encoder $E_\theta$ to generate encoded features $F= E_\theta(x_t, t, P) \in \mathbb{R}^{\frac{H}{8}\times \frac{W}{8} \times 128}$.
Next, we process $F$ to the proposed Recursive Gain Amplifier Module (RGAM), which amplify the noise in $F$ conditioned on the target ISO $K_a^{dB}$. 
During training, we randomly decompose $K_a^{dB}$ into two values $K_{a1}^{dB}$ and $K_{a2}^{dB}$, such that $K_a^{dB} = K_{a1}^{dB} + K_{a2}^{dB}$. 
Next, the noise features are recursively amplified through RGAM to generate the target noise representation $F^{\prime}\in \mathbb{R}^{\frac{H}{8}\times \frac{W}{8} \times 128}$ as 
\begin{equation}
F^{\prime} = RGAM(RGAM(F, K_{a1}^{dB}, t), K_{a2}^{dB}, t)
\end{equation}
which follows the amplification process in Eq.~\eqref{eq:signal_inde_decompose}.
By randomly decomposing $K_a^{dB}$ into $K_{a1}^{dB}$ and $K_{a2}^{dB}$, CD-RNA can leverage the unseen ISO values $K_{a1}^{dB}$ and $K_{a2}^{dB}$ during training without requiring the corresponding dark frame ground-truth. 
Specifically, RGAM employs two MLP layers to encode the ISO value and predict affine parameters, which are used to modulate features through affine transformation during fusion.  
Finally, we process $F^{\prime}$ to the decoder layers to generate the output dark frame.

To stabilize recursive learning, CD-RNA is optimized on both decomposed and non-decomposed ISO values as 
\begin{equation}
\mathcal{L}
=
\|\epsilon - \epsilon_\theta(x_t, P, K_a^{dB}, t)\|_2^2
+
\lambda \, \|\epsilon - \epsilon_\theta(x_t, P, K_{a1}^{dB}, K_{a2}^{dB}, t)\|_2^2
\end{equation}
where the first term use original target ISO value $K_a^{dB}$ to generate the target dark frame, while the second term use the decomposed ISO values $K_{a1}^{dB}$ and $K_{a2}^{dB}$ to perform recursive amplification for prediction. The weighting factor $\lambda$ = $0.3$.

\begin{figure}[tb]
\centering
\newcommand{\rowW}{\linewidth}
\noindent
\makebox[\rowW][l]{%
  \hspace*{0.1\rowW}\makebox[0pt][c]{\scriptsize48 dB}%
  \hspace*{0.2\rowW}\makebox[0pt][c]{\scriptsize\textcolor{magenta}{\textbf{54 dB}}}%
  \hspace*{0.2\rowW}\makebox[0pt][c]{\scriptsize 60 dB}%
  \hspace*{0.2\rowW}\makebox[0pt][c]{\scriptsize\textcolor{magenta}{\textbf{66 dB}}}%
  \hspace*{0.2\rowW}\makebox[0pt][c]{\scriptsize 72 dB}%
}

\vspace{1pt}

\includegraphics[width=\linewidth]{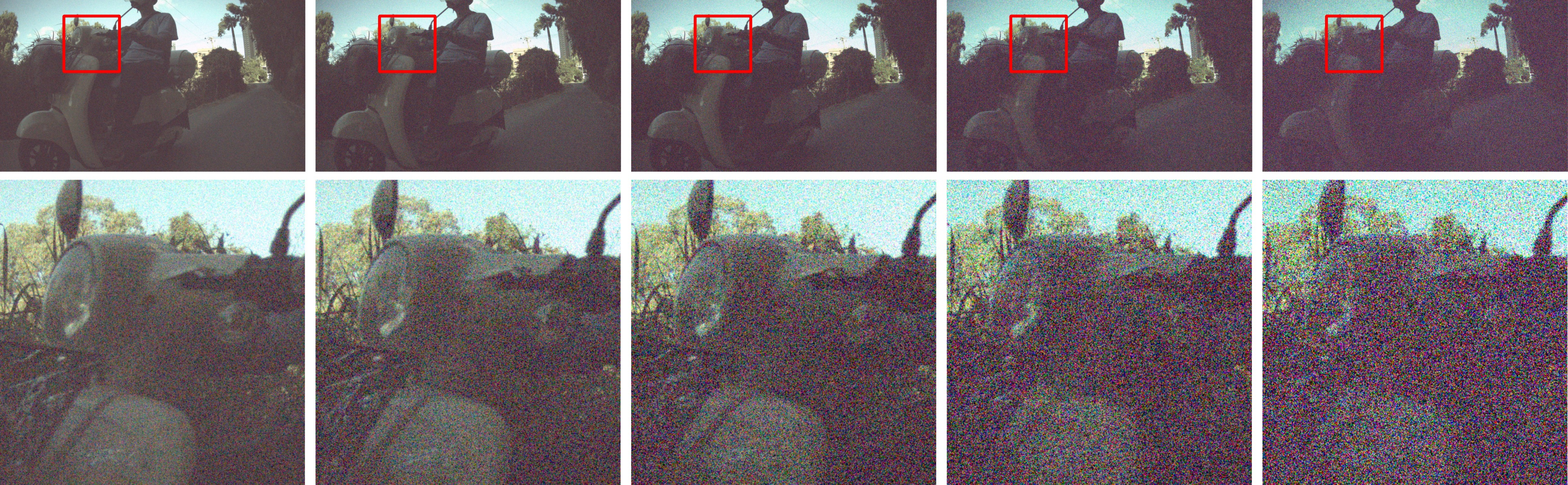}

\caption{Visualization of noisy images generated by CD-RNA. CD-RNA successfully generates noisy images at both seen ISO values ($48$ dB, $60$ dB, and $72$ dB) and unseen ISO values ($54$ dB and $66$ dB), where the noise patterns gradually increase as the ISO values increase.}
\label{fig:synthesis_noise_compare}
\vspace{-1.2em}
\end{figure}

\noindent\textbf{Inference Stage.}
During inference, the trained CD-RNA network generates ISO-conditioned dark-frame noise via the reverse diffusion process. 
Starting from Gaussian noise $x_T \sim \mathcal{N}(0, \mathbf{I})$, we iteratively sample $x_{t-1}$ from $x_t$ following Eq.~\eqref{eq:reverse_process}, where the mean is parameterized as in 
Eq.~\eqref{eq:mu_parameterization}. 
By iteratively applying denoising step from $t=T$ to $t=1$, 
we obtain the final dark-frame output $I_{\text{dark}} = x_0$ conditioned on the target ISO $K_a^{dB}$. 
To generate the final noisy images, we apply the generated dark frame to the Eq.~\eqref{eq:divide_result}, which corresponds to the signal-independent component.
For the signal-dependent component, we follow~\cite{NMOH} to synthesize the corresponding noise.
%
%
The visualization results of the generated noisy images are shown in Fig.~\ref{fig:synthesis_noise_compare}.

\section{Experiments}
\subsection{Implementation Details}

\noindent\textbf{Cross-ISO RAW Noisy Dataset (CIRD).}
To optimize CD-RNA, we collect dark frames by masking the lens using Sony IMX678 sensor. Dark frames are captured at nine ISO values \{$24$, $30$, $36$, $42$, $48$, $54$, $60$, $66$, $72$\}, each containing $400$ frames.
We divide the collected dark frames into two groups according to ISO values: seen ISO values \{$24$, $36$, $48$, $60$, $72$\} and unseen ISO values \{$30$, $42$, $54$, $66$\}.
%
%
We use $80\%$ of seen-ISO dark frames for training ($1,600$ frames), reserving the remainder and all unseen-ISO frames for testing ($2,000$ frames).
%
%
We also collect $158$ RAW images ($126$ for training and $32$ for testing) using the same sensor and synthesize clean--noisy pairs via Eq.~\eqref{eq:divide_result}.
%
%
%
%
%
For real-world evaluation, we capture $400$ RAW burst frames per scene--ISO combination across three scenes and five ISOs \{$48$, $54$, $60$, $66$, $72$\}, exclusively for testing.

\noindent\textbf{CD-RNA.}
CD-RNA is trained on the CIRD dark-frame training set for $1,000$ epochs with a batch size of $4$ and a learning rate of $1\times10^{-4}$.
%
%
After training CD-RNA, we use it to generate additional $1,600$ dark frames for both seen and unseen ISO values, each seen and unseen ISO values contain $160$ and $200$ dark frames, respectively.  
The generated dark frames are further used to synthesize clean–noisy image pairs using Eq.~\eqref{eq:divide_result}.
%
%
CD-RNA has $1$M parameters and takes $3$ minutes to generate a dark frame of size $1080\times1920\times4$.   

\noindent\textbf{Denoising Models.}
We evaluate CD-RNA using Restormer~\cite{Restormer} and SFHformer~\cite{SFHformer}.
Both models are trained on the original $1,600$ clean--noisy pairs, with and without the additional $1,600$ pairs generated by CD-RNA.
All models are evaluated on the synthetic and real-world CIRD test sets.
%
%
%
%

\subsection{Experimental Results}
\begin{table}
\centering
\scriptsize

\renewcommand{\arraystretch}{0.6}
\setlength{\tabcolsep}{3pt}

\caption{Comparison of denoising performance (PSNR/SSIM) on CIRD synthetic testing set using Restormer~\cite{Restormer}. 
The best and second-best results are boldfaced and underlined.}
\vspace{-0.5em}
\label{tab:synthesis_restormer}
\resizebox{\linewidth}{!}{
\begin{tabular}{c ccccc ccccc c}
\toprule
\multirow{2}{*}{\textbf{Method}} 
& \multicolumn{5}{c}{\textbf{Seen ISO}} 
& \multicolumn{4}{c}{\textbf{Unseen ISO}} 
& \multirow{2}{*}{\textbf{Avg.}} \\
\cmidrule(lr){2-6} \cmidrule(lr){7-10}
& 24 & 36 & 48 & 60 & 72 
& 30 & 42 & 54 & 66 
& \\
\midrule

Baseline
& \celltwo{\best{44.54}}{\best{0.981}}
& \celltwo{\second{42.50}}{\best{0.973}}
& \celltwo{39.55}{\best{0.956}}
& \celltwo{37.42}{\best{0.941}}
& \celltwo{\second{34.17}}{\best{0.906}}
& \celltwo{\best{43.55}}{\best{0.978}}
& \celltwo{\second{41.03}}{\best{0.966}}
& \celltwo{38.11}{\best{0.949}}
& \celltwo{28.57}{0.843}
& \celltwo{38.83}{0.944} \\
\midrule

+LRD
& \celltwo{44.45}{\best{0.981}}
& \celltwo{42.41}{\best{0.973}}
& \celltwo{\second{39.56}}{\best{0.956}}
& \celltwo{\second{37.44}}{\best{0.941}}
& \celltwo{34.16}{\second{0.905}}
& \celltwo{43.34}{\best{0.978}}
& \celltwo{40.22}{\second{0.965}}
& \celltwo{35.43}{0.943}
& \celltwo{\second{34.83}}{\second{0.923}}
& \celltwo{39.09}{\second{0.952}} \\
\midrule

+RNSD
& \celltwo{43.87}{\second{0.980}}
& \celltwo{41.88}{\second{0.971}}
& \celltwo{38.94}{\second{0.953}}
& \celltwo{36.76}{0.936}
& \celltwo{33.55}{0.896}
& \celltwo{42.91}{0.976}
& \celltwo{40.41}{0.963}
& \celltwo{37.83}{\second{0.945}}
& \celltwo{33.83}{0.916}
& \celltwo{38.89}{0.948} \\
\midrule

+NMOH
& \celltwo{44.44}{\best{0.981}}
& \celltwo{42.43}{\best{0.973}}
& \celltwo{39.51}{\best{0.956}}
& \celltwo{37.40}{\second{0.940}}
& \celltwo{34.15}{\best{0.906}}
& \celltwo{43.46}{\second{0.977}}
& \celltwo{40.97}{\second{0.965}}
& \celltwo{\second{38.39}}{\best{0.949}}
& \celltwo{33.05}{0.905}
& \celltwo{\second{39.31}}{0.950} \\
\midrule

+\textbf{Ours}
& \celltwo{\second{44.53}}{\best{0.981}}
& \celltwo{\best{42.51}}{\best{0.973}}
& \celltwo{\best{39.57}}{\best{0.956}}
& \celltwo{\best{37.46}}{\best{0.941}}
& \celltwo{\best{34.18}}{\best{0.906}}
& \celltwo{\second{43.54}}{\best{0.978}}
& \celltwo{\best{41.04}}{\best{0.966}}
& \celltwo{\best{38.54}}{\best{0.949}}
& \celltwo{\best{35.73}}{\best{0.925}}
& \celltwo{\best{39.68}}{\best{0.953}} \\
\bottomrule
\end{tabular}
}
\centering
\scriptsize
\renewcommand{\arraystretch}{0.6}
\setlength{\tabcolsep}{3pt}

\caption{Denoising results (PSNR/SSIM) on the CIRD synthetic testing set using SFHformer~\cite{SFHformer}. 
The best and second-best results are boldfaced and underlined, respectively.}
\vspace{-0.5em}
\label{tab:synthesis_sfhformer_m}
\resizebox{\linewidth}{!}{
\begin{tabular}{c ccccc ccccc c}
\toprule
\multirow{2}{*}{\textbf{Method}} 
& \multicolumn{5}{c}{\textbf{Seen ISO}} 
& \multicolumn{4}{c}{\textbf{Unseen ISO}} 
& \multirow{2}{*}{\textbf{Avg.}} \\
\cmidrule(lr){2-6} \cmidrule(lr){7-10}
& 24 & 36 & 48 & 60 & 72 
& 30 & 42 & 54 & 66 
& \\
\midrule

Baseline
& \celltwo{\best{44.63}}{\best{0.981}}
& \celltwo{\best{42.57}}{\best{0.974}}
& \celltwo{\best{39.56}}{\second{0.956}}
& \celltwo{\best{37.34}}{\best{0.941}}
& \celltwo{\second{34.00}}{\second{0.905}}
& \celltwo{\second{43.60}}{\best{0.978}}
& \celltwo{\best{41.07}}{\best{0.966}}
& \celltwo{38.42}{\best{0.949}}
& \celltwo{34.19}{0.920}
& \celltwo{\second{39.49}}{\second{0.952}} \\
\midrule

+LRD
& \celltwo{44.57}{\best{0.981}}
& \celltwo{42.46}{\best{0.974}}
& \celltwo{39.47}{\second{0.956}}
& \celltwo{37.25}{\second{0.940}}
& \celltwo{33.92}{0.904}
& \celltwo{43.55}{\best{0.978}}
& \celltwo{40.89}{\best{0.966}}
& \celltwo{38.16}{\best{0.949}}
& \celltwo{\second{34.54}}{\second{0.922}}
& \celltwo{39.42}{\second{0.952}} \\
\midrule

+RNSD
& \celltwo{44.02}{\best{0.981}}
& \celltwo{41.96}{\second{0.973}}
& \celltwo{39.14}{0.955}
& \celltwo{36.71}{0.939}
& \celltwo{33.64}{0.903}
& \celltwo{43.02}{\second{0.977}}
& \celltwo{40.56}{\second{0.965}}
& \celltwo{38.06}{\second{0.948}}
& \celltwo{34.24}{\second{0.922}}
& \celltwo{39.04}{0.951} \\
\midrule

+NMOH
& \celltwo{44.54}{\best{0.981}}
& \celltwo{42.50}{\best{0.974}}
& \celltwo{\second{39.49}}{\best{0.957}}
& \celltwo{\second{37.32}}{\best{0.941}}
& \celltwo{\best{34.06}}{\best{0.906}}
& \celltwo{43.53}{\best{0.978}}
& \celltwo{40.99}{\best{0.966}}
& \celltwo{\second{38.44}}{\best{0.949}}
& \celltwo{33.43}{0.917}
& \celltwo{39.37}{\second{0.952}} \\
\midrule

+\textbf{Ours}
& \celltwo{\second{44.59}}{\best{0.981}}
& \celltwo{\second{42.55}}{\best{0.974}}
& \celltwo{\best{39.56}}{\best{0.957}}
& \celltwo{\second{37.32}}{\best{0.941}}
& \celltwo{33.98}{\second{0.905}}
& \celltwo{\best{43.61}}{\best{0.978}}
& \celltwo{\second{41.06}}{\best{0.966}}
& \celltwo{\best{38.48}}{\best{0.949}}
& \celltwo{\best{35.68}}{\best{0.925}}
& \celltwo{\best{39.67}}{\best{0.953}} \\
\bottomrule
\end{tabular}
}

\vspace{-2em}
\end{table}
\begin{table}
\centering
\caption{Denoising results on the CIRD real-wold dataset using Restormer.}
\vspace{-0.5em}
\label{tab:real_restormer}
\scriptsize
\resizebox{0.9\linewidth}{!}{
\begin{tabular}{c ccc cc c}
\toprule
\multirow{2}{*}{\textbf{Method}}
& \multicolumn{3}{c}{\textbf{Seen ISO}}
& \multicolumn{2}{c}{\textbf{Unseen ISO}}
& \multirow{2}{*}{\textbf{Avg.}} \\
\cmidrule(lr){2-4} \cmidrule(lr){5-6}
& 48 & 60 & 72
& 54 & 66
& \\
\midrule

Baseline
& \celltwo{42.99}{\second{0.989}}
& \celltwo{35.31}{\best{0.984}}
& \celltwo{26.17}{\second{0.945}}
& \celltwo{40.19}{0.987}
& \celltwo{29.95}{0.964}
& \celltwo{34.92}{0.974} \\
\midrule

+LRD~\cite{LRD}
& \celltwo{41.67}{\second{0.989}}
& \celltwo{35.25}{\best{0.984}}
& \celltwo{26.14}{\second{0.945}}
& \celltwo{39.67}{\second{0.988}}
& \celltwo{31.67}{\best{0.972}}
& \celltwo{34.88}{\second{0.976}} \\
\midrule

+RNSD~\cite{RNSD}
& \celltwo{41.07}{0.987}
& \celltwo{35.05}{0.978}
& \celltwo{26.02}{0.931}
& \celltwo{38.79}{0.984}
& \celltwo{30.23}{0.958}
& \celltwo{34.23}{0.968} \\
\midrule

+NMOH~\cite{NMOH}
& \celltwo{\second{43.15}}{\best{0.990}}
& \celltwo{\second{35.48}}{\best{0.984}}
& \celltwo{\second{26.19}}{\second{0.946}}
& \celltwo{\second{40.45}}{\best{0.989}}
& \celltwo{\second{31.72}}{\best{0.972}}
& \celltwo{\second{35.40}}{\second{0.976}} \\
\midrule

+\textbf{Ours}
& \celltwo{\best{43.18}}{\best{0.990}}
& \celltwo{\best{35.80}}{\best{0.984}}
& \celltwo{\best{26.35}}{\best{0.947}}
& \celltwo{\best{40.52}}{\second{0.988}}
& \celltwo{\best{32.18}}{\best{0.972}}
& \celltwo{\best{35.61}}{\best{0.976}} \\
\bottomrule
\end{tabular}
}
\end{table}

\begin{table}
\centering
\caption{Denoising results on the CIRD real-wold dataset using SFHformer.}
\label{tab:real_sfhformer}
\scriptsize
\resizebox{0.9\linewidth}{!}{
\begin{tabular}{c ccc cc c}
\toprule
\multirow{2}{*}{\textbf{Method}}
& \multicolumn{3}{c}{\textbf{Seen ISO}}
& \multicolumn{2}{c}{\textbf{Unseen ISO}}
& \multirow{2}{*}{\textbf{Avg.}} \\
\cmidrule(lr){2-4} \cmidrule(lr){5-6}
& 48 & 60 & 72
& 54 & 66
& \\
\midrule

Baseline
& \celltwo{42.65}{\best{0.990}}
& \celltwo{35.22}{\best{0.984}}
& \celltwo{26.37}{\second{0.948}}
& \celltwo{39.84}{\second{0.988}}
& \celltwo{\second{32.58}}{\best{0.973}}
& \celltwo{35.33}{\best{0.977}} \\
\midrule

+LRD~\cite{LRD}
& \celltwo{42.49}{\best{0.990}}
& \celltwo{\second{35.47}}{\best{0.984}}
& \celltwo{\best{26.74}}{\best{0.951}}
& \celltwo{39.96}{\second{0.988}}
& \celltwo{31.70}{0.971}
& \celltwo{35.27}{\best{0.977}} \\
\midrule

+RNSD~\cite{RNSD}
& \celltwo{41.86}{0.975}
& \celltwo{35.42}{\second{0.983}}
& \celltwo{26.20}{0.944}
& \celltwo{39.54}{0.987}
& \celltwo{30.92}{0.970}
& \celltwo{34.79}{0.975} \\
\midrule

+NMOH~\cite{NMOH}
& \celltwo{\second{42.69}}{\best{0.990}}
& \celltwo{35.17}{\second{0.983}}
& \celltwo{\second{26.41}}{0.947}
& \celltwo{\second{40.05}}{\second{0.988}}
& \celltwo{\best{32.65}}{\best{0.973}}
& \celltwo{\second{35.39}}{0.976} \\
\midrule

+\textbf{Ours}
& \celltwo{\best{43.01}}{\best{0.990}}
& \celltwo{\best{35.95}}{\best{0.984}}
& \celltwo{\second{26.41}}{\second{0.948}}
& \celltwo{\best{40.51}}{\best{0.988}}
& \celltwo{32.38}{\second{0.972}}
& \celltwo{\best{35.65}}{\best{0.977}} \\
\bottomrule
\end{tabular}
}
\end{table}

\noindent\textbf{Quantitative Results.}
We evaluate the denoising performance of two baselines and their CD-RNA-enhanced version on the CIRD synthetic testing set in Tab.~\ref{tab:synthesis_restormer} and Tab.~\ref{tab:synthesis_sfhformer_m}, where ``Baseline'' and ``+Ours'' denote the denoising performance without and with CD-RNA, respectively. 
Additionally, we also compare CD-RNA with three state-of-the-art noise data synthesis methods, including LRD~\cite{LRD}, RNSD~\cite{RNSD}, and NMOH~\cite{NMOH}. 
Tab.~\ref{tab:synthesis_restormer} and Tab.~\ref{tab:synthesis_sfhformer_m} show that CD-RNA achieves the best average performance.
CD-RNA significantly improves baseline performance on unseen ISO values, especially at the higher ISO value $66$, where CD-RNA improves Restormer baseline by $7.16$ dB and SFHformer baseline by $1.49$ dB in PSNR.
%
%
The substantial improvements demonstrate that CD-RNA successfully learns continuous ISO-dependent noise transitions and can effectively generalize to unseen high-noise regimes.

Additionally, we evaluate the denoising performance of two baselines and their CD-RNA-enhanced version on the CIRD real-wold dataset in Tab.~\ref{tab:real_restormer} and Tab.~\ref{tab:real_sfhformer}.
%
Consistently, CD-RNA achieves the best average performance on both Restormer and SFHformer.
%
These results demonstrate the effectiveness of CD-RNA for realistic noise synthesis and denoising performance improvement.


\noindent\textbf{Qualitative Comparison.}
\begin{figure}[!t]
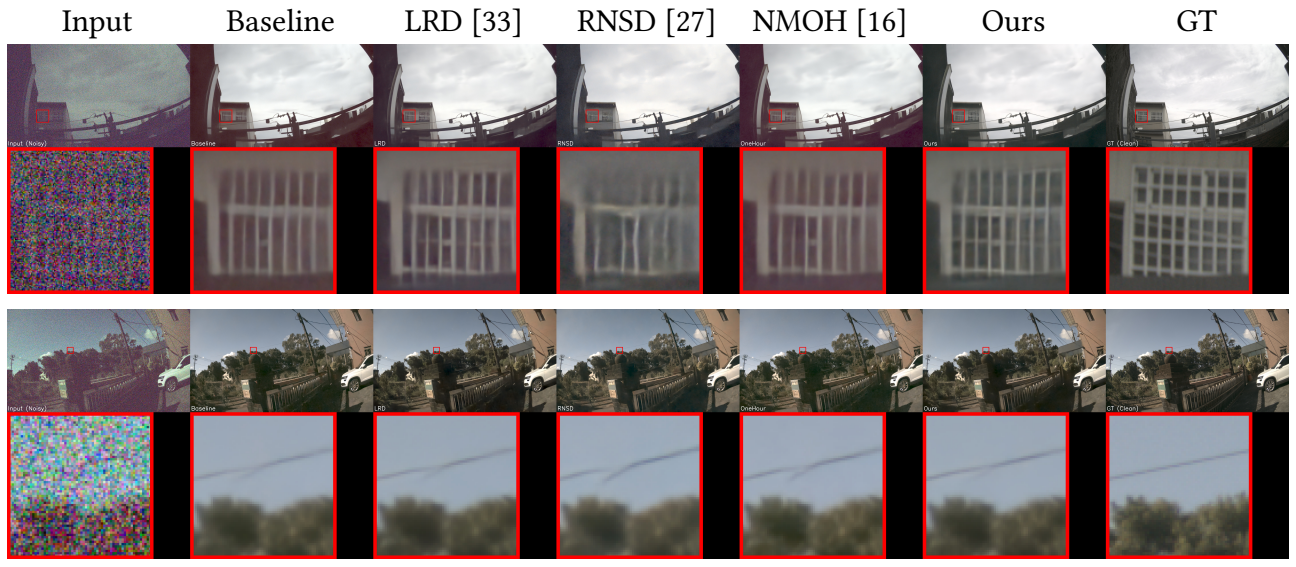

\centering


\newcommand{\rowW}{\linewidth}
\noindent
\makebox[\rowW][l]{%
  \hspace*{0.07\rowW}\makebox[0pt][c]{\scriptsize\text{Input}}%
  \hspace*{0.143\rowW}\makebox[0pt][c]{\scriptsize\text{Baseline}}%
  \hspace*{0.143\rowW}\makebox[0pt][c]{\scriptsize\text{LRD}~\cite{LRD}}%
  \hspace*{0.143\rowW}\makebox[0pt][c]{\scriptsize\text{RNSD}~\cite{RNSD}}%
  \hspace*{0.143\rowW}\makebox[0pt][c]{\scriptsize\text{NMOH}~\cite{NMOH}}%
  \hspace*{0.143\rowW}\makebox[0pt][c]{\scriptsize\text{Ours}}%
  \hspace*{0.143\rowW}\makebox[0pt][c]{\scriptsize\text{GT}}%
}


\includegraphics[width=\linewidth]{visualization/Restormer/ISO66_17_fisheye0085_310_690_ROI.pdf}
\vspace{-1em}

\includegraphics[width=\linewidth]{visualization/SFHformer/ISO66_51_fisheye0095_630_400_ROI.pdf}
\vspace{-1pt}

\vspace{-1.5em}
\caption{Visual comparison on the CIRD synthetic testing set. 
The first and second rows show results using Restormer~\cite{Restormer} and SFHformer~\cite{SFHformer}, respectively. 
Zoomed-in patches are provided for better visualization.}
\label{fig:synthesis}
\vspace{-1em}
\end{figure}
\begin{figure}[!t]
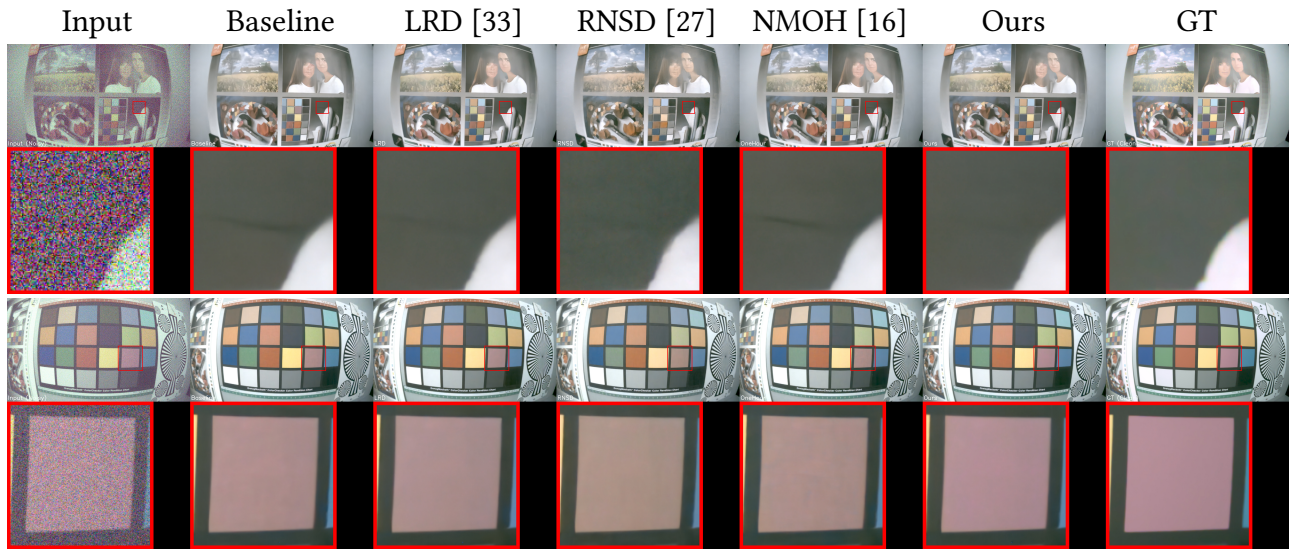

\centering


\newcommand{\rowW}{\linewidth}
\noindent
\makebox[\rowW][l]{%
  \hspace*{0.07\rowW}\makebox[0pt][c]{\scriptsize\text{Input}}%
  \hspace*{0.143\rowW}\makebox[0pt][c]{\scriptsize\text{Baseline}}%
  \hspace*{0.143\rowW}\makebox[0pt][c]{\scriptsize\text{LRD}~\cite{LRD}}%
  \hspace*{0.143\rowW}\makebox[0pt][c]{\scriptsize\text{RNSD}~\cite{RNSD}}%
  \hspace*{0.143\rowW}\makebox[0pt][c]{\scriptsize\text{NMOH}~\cite{NMOH}}%
  \hspace*{0.143\rowW}\makebox[0pt][c]{\scriptsize\text{Ours}}%
  \hspace*{0.143\rowW}\makebox[0pt][c]{\scriptsize\text{GT}}%
}


\includegraphics[width=\linewidth]{visualization/Restormer/4card_ISO72_20211114102655_85_raw_3840x2160_7680_1320_600_ROI.pdf}

\includegraphics[width=\linewidth]{visualization/SFHformer/color_ISO60_20211114093835_226_raw_3840x2160_7680_1165_500_ROI.pdf}

\vspace{-1em}
\caption{Visual comparison on the CIRD real-world dataset. 
The first and second rows show results using Restormer~\cite{Restormer} and SFHformer~\cite{SFHformer}, respectively. 
Zoomed-in patches are provided for better visualization.}
\label{fig:real}
\vspace{-0.5em}
\end{figure}
We qualitatively compare CD-RNA with state-of-the-art noise synthesis methods, including LRD~\cite{LRD}, RNSD~\cite{RNSD}, and NMOH~\cite{NMOH} on the CIRD synthetic testing set using Restormer and SFHformer in Fig.~\ref{fig:synthesis}.
%
These results demonstrate that the CD-RNA-enhanced denoising models achieve the best denoising performance among all competing methods.
In Fig.~\ref{fig:synthesis}, existing methods exhibit either geometric distortion (LRD~\cite{LRD}, RNSD~\cite{RNSD}), or insufficient detail recovery with minor color inconsistency (NMOH~\cite{NMOH}). In contrast, our CD-RNA better preserves window grids and maintains thin structures such as power lines, yielding structures closer to the ground truth.
Additionally, we qualitatively compare CD-RNA with state-of-the-art noise synthesis methods on the CIRD real-wold dataset using Restormer and SFHformer in Fig.~\ref{fig:real}. 
In Fig.~\ref{fig:real}, competing methods exhibit structured noise, fixed-pattern artifacts, or noticeable color shifts in uniform regions. In contrast, CD-RNA produces cleaner homogeneous areas and more faithful color reproduction.

\subsection{Ablation Studies}
\begin{figure}[t]
\centering

\begin{minipage}{0.48\linewidth}
\centering
\scriptsize
\setlength{\tabcolsep}{3pt}
\renewcommand{\arraystretch}{1.2}
\captionof{table}{Effect of ISO-decomposed strategy and Diffusion Process.}
\vspace{-1em}
\label{tab:ablation_recursive_diffusion}
\resizebox{1\linewidth}{!}{
\begin{tabular}{cccc}
\toprule
\multicolumn{2}{c}{\textbf{Setting}} &
\multicolumn{2}{c}{\textbf{Score}} \\
\cmidrule(lr){1-2}
\cmidrule(lr){3-4}
\textbf{ISO-dec.} & \textbf{Diff.} &
\textbf{PSNR} & \textbf{SSIM} \\
\midrule
 &  & 39.26 & 0.951 \\
 & $\checkmark$ & 39.46 & 0.952 \\
$\checkmark$ & $\checkmark$ & \best{39.68} & \best{0.953} \\
\bottomrule
\end{tabular}
}
\end{minipage}%
\hfill
\begin{minipage}{0.48\linewidth}
\centering
\footnotesize
\renewcommand{\arraystretch}{0.75}
\setlength{\tabcolsep}{3pt}
\captionof{table}{Average dark noise distribution comparison.}
\label{tab:rgam_validation}
\resizebox{0.9\linewidth}{!}{
\begin{tabular}{c cc}
\toprule
\textbf{Metric} 
& \textbf{$\lambda = 0$}
& \textbf{$\lambda = 0.3$} \\
\midrule

\celltwo{$\mathbf{R^2}\uparrow$}{$\textbf{JSD}\downarrow$}
& \celltwo{0.9715}{0.0425}
& \celltwo{\best{0.9875}}{\best{0.0375}} \\

\bottomrule
\end{tabular}
}
\end{minipage}%


\begin{minipage}{0.49\linewidth}
\centering
\includegraphics[width=\linewidth]
{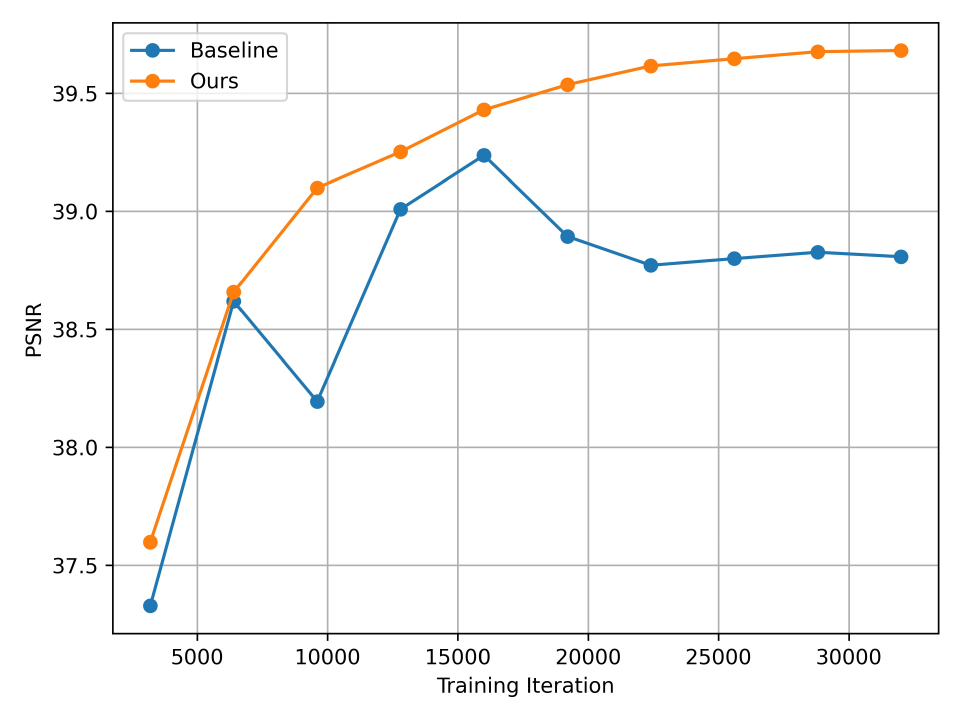}
\captionof{figure}{Effect of Training Iterations.}
\label{fig:training_iteration}
\end{minipage}
\hfill
\begin{minipage}{0.49\linewidth}
\centering
\includegraphics[width=\linewidth]
{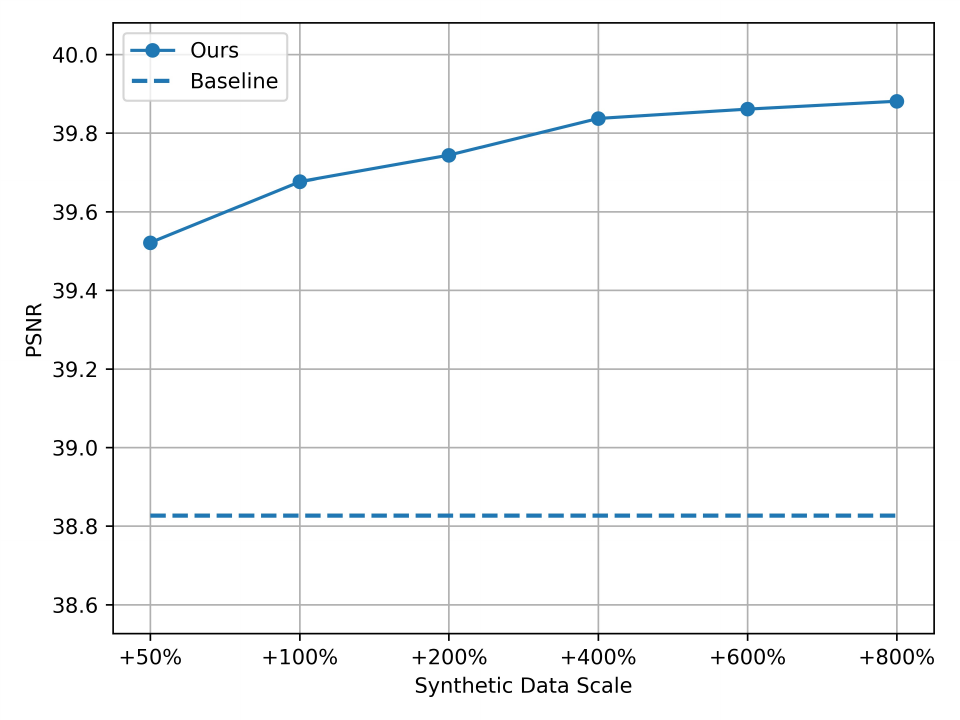}
\captionof{figure}{Effect of the number of augmented samples.}
\label{fig:synthetic_datascale}
\end{minipage}

\vspace{-2em}

\end{figure}

\noindent\textbf{Effect of ISO decomposition strategy \& Diffusion Process.}
Table~\ref{tab:ablation_recursive_diffusion} evaluates the effectiveness of the ISO decomposition strategy and the diffusion process in CD-RNA.
The first row denotes the baseline without using the ISO decomposition strategy and the diffusion process in CD-RNA.
%
%
The second row shows that introducing the diffusion process improves the baseline by 0.2 dB.
In the last row, incorporating the ISO-decomposition strategy into the diffusion framework further improves performance by 0.42 dB over the baseline, indicating that the proposed design more effectively captures ISO-dependent noise characteristics and improves denoising.

\noindent\textbf{Quantitative Results of Synthesized Dark Frames.}
Tab.~\ref{tab:rgam_validation} compares the synthesized noise distributions with and without the recursive ISO decomposition loss.
Introducing the recursive loss ($\lambda=0.3$) improves the R$^2$ score from $0.9715$ to $0.9875$ and JSD from $0.0425$ to $0.0375$, indicating that recursive ISO decomposition generates noise distributions closer to real dark-frame statistics, rather than simply attributing this to increased data diversity.

\noindent\textbf{Effect of Training Iterations.}
Fig.~\ref{fig:training_iteration} illustrates the PSNR trends of the baseline denoising model and CD-RNA-enhanced denoising models across training iterations.
CD-RNA-enhanced version exhibits a stable and nearly monotonic improvement, gradually converging at higher iterations. 
In contrast, the baseline improves initially but exhibits noticeable fluctuations and performance degradation in later training stages. 
This behavior occurs because the baseline model tends to overfit the original training data, whereas the CD-RNA-enhanced model leverages additional augmented data to achieve more stable performance improvements.

\noindent\textbf{Effect of the number of augmented samples.}
Fig.~\ref{fig:synthetic_datascale} illustrates the impact of the number of augmented samples by CD-RNA.
As the number of augmented samples increases, CD-RNA consistently enhances denoising performance over the baseline, indicating that the generated noise effectively enriches the training distribution.

\noindent\textbf{Evaluation on Out-of-Distribution ISO.}
Tab.~\ref{tab:extrapolation} evaluates CD-RNA under unseen interpolation and extrapolation ISO settings.
%
%
Notably, CD-RNA provides larger improvements under challenging extrapolation conditions, achieving a $4.17$ dB gain at ISO $72$.
This result indicates that CD-RNA effectively generalizes to unseen ISO-dependent noise conditions beyond the training distribution.
\begin{table}[t]
\centering
\scriptsize
\renewcommand{\arraystretch}{0.75}
\setlength{\tabcolsep}{3pt}

\caption{Evaluation in PSNR (upper) /SSIM (lower)  under the extrapolation setting on the CIRD synthetic dataset using SFHformer.}
\label{tab:extrapolation}

\resizebox{\linewidth}{!}{
\begin{tabular}{c cccc ccc cc c}
\toprule
\multirow{3}{*}{\textbf{Method}} 
& \multicolumn{4}{c}{\textbf{Seen ISO}} 
& \multicolumn{5}{c}{\textbf{Unseen ISO}} 
& \multirow{3}{*}{\textbf{Avg.}} \\

\cmidrule(lr){2-5} \cmidrule(lr){6-10}

& \multicolumn{4}{c}{} 
& \multicolumn{3}{c}{\textbf{Interpolate}} 
& \multicolumn{2}{c}{\textbf{Extrapolate}} 
& \\

\cmidrule(lr){6-8} \cmidrule(lr){9-10}

& 30 & 42 & 54 & 66 
& 36 & 48 & 60 
& 24 & 72
& \\
\midrule

Baseline
& \celltwo{\best{43.21}}{\best{0.977}}
& \celltwo{\best{41.11}}{\best{0.968}}
& \celltwo{38.03}{\best{0.946}}
& \celltwo{\best{35.73}}{\best{0.928}}
& \celltwo{\best{42.17}}{\best{0.973}}
& \celltwo{39.53}{\best{0.958}}
& \celltwo{36.63}{0.937}
& \celltwo{\best{44.51}}{\best{0.981}}
& \celltwo{26.88}{0.829}
& \celltwo{38.64}{0.944} \\

\midrule

+\textbf{Ours}
& \celltwo{43.14}{\best{0.977}}
& \celltwo{41.10}{\best{0.968}}
& \celltwo{\best{38.04}}{\best{0.946}}
& \celltwo{35.71}{0.927}
& \celltwo{42.12}{\best{0.973}}
& \celltwo{\best{39.54}}{\best{0.958}}
& \celltwo{\best{37.00}}{\best{0.938}}
& \celltwo{44.47}{\best{0.981}}
& \celltwo{\best{31.05}}{\best{0.889}}
& \celltwo{\best{39.13}}{\best{0.951}} \\

\bottomrule
\end{tabular}
}
\vspace{-2em}
\end{table}

\begin{table}[t]
\centering
\footnotesize
\setlength{\tabcolsep}{2pt}
\renewcommand{\arraystretch}{0.9}

\caption{Cross-sensor performance evaluation (PSNR/SSIM) on the SID dataset.}
\label{tab:sid_results}
\resizebox{0.8\linewidth}{!}{
\begin{tabular}{cccccc}
\toprule
\textbf{Dataset}
& Baseline
& +LRD
& +RNSD
& +NMOH
& +Ours \\
\midrule

SID\cite{SID}
& \celltwo{28.50}{0.757}
& \celltwo{\second{28.57}}{\second{0.767}}
& \celltwo{24.55}{0.601}
& \celltwo{28.43}{0.747}
& \celltwo{\best{28.69}}{\best{0.770}} \\

\bottomrule
\end{tabular}
}
\vspace{-2em}
\end{table}
\noindent\textbf{Evaluation on Cross-Sensor Generalization.}
Tab.~\ref{tab:sid_results} evaluates CD-RNA on the SID dataset~\cite{SID}, which contains real RAW images captured by a different camera sensor from CIRD.
CD-RNA achieves the best performance, improving the SFHformer baseline from $28.50/0.757$ to $28.69/0.770$ (PSNR/SSIM).
This result indicates that the proposed continuous ISO modeling effectively generalizes across different sensors and real-world noise distributions.

\section{Conclusion}  
We proposed Continuous Diffusion-based Raw Noise Augmentation (CD-RNA), which generates dark frames conditioned on a target ISO value for RAW noise augmentation.
CD-RNA implicitly models noise representations in a continuous ISO space, enabling the generation of realistic noise patterns at ISO values that are unseen during training.
Additionally, we introduced a Recursive Gain Amplifier Module (RGAM), which leverages the physical formation mechanism of sensor noise to guide the noise synthesis process.
%
By sampling across diverse ISO values, CD-RNA can synthesize a wide range of noise patterns to effectively augment training datasets and improve the performance of denoising models.
Extensive experiments on both synthetic and real-world benchmarks demonstrate that CD-RNA consistently improves state-of-the-art denoising models across seen and unseen ISO settings.

\bibliographystyle{ACM-Reference-Format}
\bibliography{main}

\end{document}